\documentclass[letterpaper, 10 pt, conference, twoside]{ieeeconf}

\IEEEoverridecommandlockouts                              

\usepackage{graphics} 
\usepackage{epsfig} 
\usepackage{times} 
 
\usepackage{float}
\usepackage{stfloats} 

\let\labelindent\relax
\usepackage{enumitem}
\usepackage{cite}
\usepackage{booktabs}
\usepackage{amsmath,amssymb,amsfonts}
\usepackage{algorithmic}
\usepackage{setspace}
\usepackage{subcaption} 
\usepackage{graphicx}
\usepackage{textcomp}
\usepackage[table,xcdraw]{xcolor}
\usepackage{multirow}
\usepackage{threeparttable}
\usepackage{tabularx}
\usepackage{mathtools}
\usepackage{caption}
\usepackage{pifont}
\usepackage{nameref}
\usepackage{tikz}
\usetikzlibrary{arrows.meta,positioning}

\definecolor{gradient1}{RGB}{187, 210, 160} 
\definecolor{gradient2}{RGB}{227, 230, 189}
\definecolor{gradient3}{RGB}{253, 240, 207} 
\definecolor{gradient4}{RGB}{254, 232, 204} 
\definecolor{gradient5}{RGB}{246, 206, 190}
\definecolor{gradient6}{RGB}{231, 178, 172}

\definecolor{g9}{RGB}{238, 192, 181}
\definecolor{g8}{RGB}{246, 206, 190}
\definecolor{g7}{RGB}{252, 220, 198}
\definecolor{g6}{RGB}{254, 232, 204}
\definecolor{g5}{RGB}{254, 236, 205}
\definecolor{g4}{RGB}{253, 240, 207}
\definecolor{g3}{RGB}{227, 230, 189}
\definecolor{g2}{RGB}{187, 210, 160}
\definecolor{g1}{RGB}{168, 201, 146}

\usepackage[free-standing-units=true]{siunitx}
\newcommand{\rom}[1]{\uppercase\expandafter{\romannumeral #1\relax}}
\usepackage{array}
\newcommand{\PreserveBackslash}[1]{\let\temp=\\#1\let\\=\temp}
\newcolumntype{C}[1]{>{\PreserveBackslash\centering}p{#1}}
\newcolumntype{R}[1]{>{\PreserveBackslash\raggedleft}p{#1}}
\newcolumntype{L}[1]{>{\PreserveBackslash\raggedright}p{#1}}

\newcommand{\fref}[1]{Fig. \ref{#1}}

\makeatletter
\let\NAT@parse\undefined
\makeatother

\usepackage{etoolbox}
\AtBeginEnvironment{table}{\setlength{\belowcaptionskip}{5pt}}
\AtBeginEnvironment{table*}{\setlength{\belowcaptionskip}{5pt}}

\usepackage[hidelinks]{hyperref}

\usepackage{cleveref}
\usepackage{bm}
\usepackage{gensymb}
\usepackage{colortbl}

\newcommand{\ours}{I-Init}
\newcommand{\rpaiding}{\textit{rp aiding}}

\definecolor{c1}{RGB}{130,20,20}    
\definecolor{c2}{RGB}{165,45,30}
\definecolor{c3}{RGB}{190,80,35}
\definecolor{c4}{RGB}{165,140,45}
\definecolor{c5}{RGB}{115,150,55}
\definecolor{c6}{RGB}{75,125,50}
\definecolor{c7}{RGB}{35,100,45}    
\definecolor{ourgray}{gray}{0.9}
\definecolor{ourrow}{RGB}{255,243,205}  

\newcommand{\cmark}{\textcolor{c7}{\ding{51}}}
\newcommand{\xmark}{\textcolor{c1}{\ding{55}}}

\DeclareMathOperator{\Exp}{Exp}
\DeclareMathOperator{\Log}{Log}

\begin{document}

\title{
    \textbf{\ours: IMU-Only Initialization for Learning Inertial Odometry}
    \\[10pt]
    {\large\href{https://i-init.github.io/}
    {\textcolor{blue}{i-init.github.io}}}
}

\author{
    \textbf{Weison Huang}\textsuperscript{1},
    \textbf{Xiang Fei}\textsuperscript{1},
    \textbf{Junyi Geng}\textsuperscript{2,*},
    \textbf{Wenshan Wang}\textsuperscript{1,*},\\[2pt]
    \textbf{Sebastian Scherer}\textsuperscript{1,*},
    \textbf{Yuheng Qiu}\textsuperscript{1,3,*}
    \\[4pt]
    {\large
    \textsuperscript{1}Carnegie Mellon University,
    \textsuperscript{2}Pennsylvania State University,
    \textsuperscript{3}Amazon FAR}
    \thanks{\textsuperscript{*}These authors supervised this work equally.}%
}

\thispagestyle{empty}
\pagestyle{headings}
\makeatletter
\g@addto@macro\@maketitle{
  \captionsetup{type=figure}\setcounter{figure}{0}
  \centering
\includegraphics[width=\textwidth]{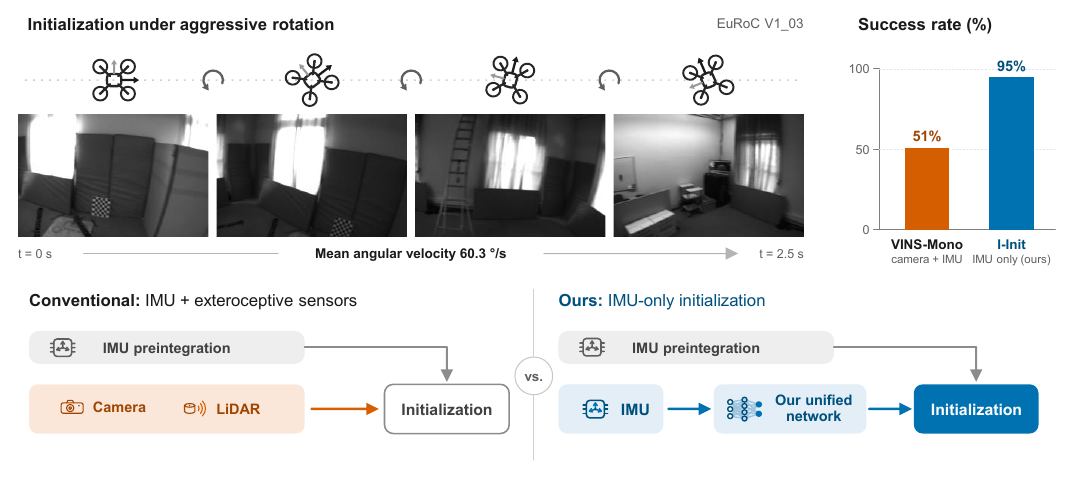}
	\captionof{figure}{\textbf{IMU-only initialization.} The conventional method estimates the initial state through multi-sensor fusion. In contrast, \ours{} initializes the gravity direction, initial velocity, and gyroscope bias using only IMU measurements and learned velocity predictions without exteroceptive sensing. On the EuRoC dataset, \ours{} achieves a 95\% initialization success rate, compared with only 51\% for the visual-inertial VINS-Mono baseline.}
	\label{fig:eyecatcher}
}

\makeatother

\maketitle
\begin{abstract}
State initialization in simultaneous localization and mapping (SLAM) typically relies on exteroceptive sensors or ground-truth states.
However, exteroceptive sensors might fail under challenging conditions, such as aggressive motion, geometry degradation, and poor illumination. 
Inertial Measurement Units (IMU) are robust to environmental changes. 
This motivates a fundamental question: Can the state be initialized using only IMU? 
We present \ours{}, an IMU-only method that initializes the gravity direction, velocity, and gyroscope bias during motion.
\ours{} leverages a unified Transformer-based Motion Network that predicts body-frame velocity and roll \& pitch from IMU measurements.
The same predictions serve both initialization and odometry.
\ours{} achieves comparable accuracy with visual-inertial methods.
On EuRoC, \ours{} achieves a higher initialization success rate, 95\% versus VINS-Mono's 51\%.
It also attains a lower average gravity-direction error than VINS-Mono (1.45$\degree$ versus 1.61$\degree$).
On EuRoC, Blackbird, and TLIO, odometry initialized by \ours{} stays within 0.07~m absolute trajectory error of ground-truth-initialized odometry.
\end{abstract}


\section{Introduction}
\label{sec}

State initialization is a critical step in robotic navigation and simultaneous localization and mapping (SLAM).
Initialization errors can propagate into the estimated trajectory. In practice, initialization may be required under highly uncertain initial conditions, such as when a UAV starts operating while already airborne or when a robot restarts its state estimator after a tracking failure.
Existing systems obtain the initial state either by fusing inertial measurement units (IMUs) with exteroceptive sensors, such as cameras~\cite{qin2018vins,campos2020inertial} or LiDAR~\cite{zhu2022robust,xu2025dynamic}, or by assuming that the ground-truth initial state is given~\cite{tlio,qiu2025airio}.
Both approaches have limitations during deployment.
Ground truth is unavailable at deployment, and sensor fusion inherits the failure modes of exteroceptive sensing: cameras lose tracking under aggressive motion, poor illumination, and low texture~\cite{zhao2024subt}, while LiDAR registration becomes ill-conditioned in geometrically degenerate scenes.

IMUs are free of these limitations: they measure motion directly, independent of scene appearance and geometry.
Recent learning-based inertial odometry (IO) methods exploit this property, regressing motion from IMU measurements to substantially reduce inertial drift~\cite{tlio,qiu2025airio}.
However, these methods still rely on prior knowledge of the initial state or externally estimated attitude.
TLIO is evaluated with ground-truth initial velocity and attitude~\cite{tlio}, and AirIO takes an estimated attitude as network input~\cite{qiu2025airio}; both presume an already initialized state.
Classical IMU-only alignment requires a stationary interval~\cite{wu2011alignment,skog2010zero} and therefore cannot recover a nonzero initial velocity.
This raises our central questions:

\textbf{Can we initialize the state using only IMU? 
Can inertial odometry operate without attitude prior?}

To address these questions, we propose \ours{}, an IMU-only initialization method for inertial-aided state estimation (\fref{fig:eyecatcher}).
\ours{} leverages a unified Transformer-based Motion Network that predicts body-frame velocity, roll \& pitch, and their uncertainties directly from IMU measurements, without attitude input.
During initialization, \ours{} aligns the predicted velocities with IMU preintegration to estimate gravity direction and initial velocity, while the predicted roll \& pitch further constrain gravity and gyroscope bias.
The resulting state initializes an Extended Kalman Filter (EKF), which then fuses velocity predictions from the unified motion network with motion estimates obtained through IMU preintegration.
Together, these components form a complete IMU-only pipeline that requires neither exteroceptive sensors nor ground-truth initialization.

The main contributions of this work are:
\begin{enumerate}
\item We propose \ours{}, an IMU-only initialization method that estimates the gravity direction, initial velocity, and gyroscope bias from learned motion constraints and IMU preintegration. On EuRoC, \ours{} attains a lower average gravity-direction error than VINS-Mono ($1.45\degree$ versus $1.61\degree$).
It also achieves a higher initialization success rate, 95\% versus 51\%.

\item We develop a unified Transformer-based Motion Network that serves both initialization and odometry. Without attitude input, it predicts body-frame velocity, roll \& pitch, and their uncertainties. Our Motion Network achieves the lowest absolute trajectory error (ATE) among EKF-based IO methods on EuRoC and TLIO, with 2.970~m and 1.353~m, respectively.
\item We demonstrate a complete IMU-only pipeline from initialization to odometry. On EuRoC, Blackbird, and TLIO, odometry initialized by \ours{} achieves ATEs of 2.907~m, 2.791~m, and 1.349~m, respectively, compared with 2.970~m, 2.759~m, and 1.353~m under ground-truth initialization using the same EKF. The resulting ATE differences are within 0.07~m across all three datasets.
\end{enumerate}

\section{Related Work}
\label{sec:related_work}

\subsection{Learning-Based Inertial Odometry}

Learning-based IO replaces double integration with motion regressed from short windows of IMU measurements.
Early methods predict motion in polar or heading-normalized representations. 
IONet~\cite{ionet} regresses displacement and heading changes in polar coordinates, while RIDI~\cite{ridi} and RoNIN~\cite{ronin} estimate motion in gravity-aligned frames. 
The latter methods rely on orientation estimates to transform IMU measurements into their prediction frames.
TLIO~\cite{tlio} fuses learned displacement and its uncertainty in an EKF, and later methods improve the network with transformer encoders~\cite{vaswani2017attention}, such as CTIN~\cite{ctin}, or efficient convolutional architectures, such as IMUNet~\cite{imunet}.
For aerial vehicles, IMO~\cite{imo} incorporates rotor thrust, AirIMU~\cite{qiu2023airimu} learns IMU corrections and measurement uncertainty, and AirIO~\cite{qiu2025airio} predicts velocity in the body frame from IMU measurements and attitude estimates.
Body-frame prediction is particularly relevant to initialization: Body-frame velocity prediction avoids the need for attitude-dependent coordinate transformations. When performed without attitude input, it also removes the dependence on an initial attitude estimate required for preintegration, allowing the predicted velocities to constrain the unknown initial state.

Learning has also been applied to orientation estimation from IMU measurements.
Some methods learn gyroscope corrections that reduce attitude drift in open-loop integration~\cite{brossard2020denoising}.
Others, such as RIANN~\cite{weber2021riann}, estimate orientation from accelerometer and gyroscope measurements alone and, because heading is then unobservable, evaluate only roll \& pitch.
These estimators track orientation over time, whereas \ours{} uses learned roll \& pitch as a constraint on the gravity direction and gyroscope bias during initialization.

Most learning-based IO methods are evaluated under oracle initialization, which tests motion estimation and filtering but not startup without a reference state.
TLIO assumes an externally supplied initial state and uses ground-truth velocity and roll \& pitch in its experiments, while fixing yaw and position through priors~\cite{tlio}.
AirIO takes estimated attitude as a network input~\cite{qiu2025airio}, which couples motion prediction to an upstream orientation estimate. 
Using AirIO's predicted body-frame velocity to constrain the initial state would introduce a circular dependency.
\ours{} closes this gap: its Motion Network predicts body-frame velocity and roll \& pitch from IMU measurements alone, so the same predictions first initialize the EKF and then update it.

\subsection{Model-based Inertial Initialization}

An inertial estimator needs initial orientation, velocity, position, and bias values.
For odometry, the initial position and yaw can be chosen arbitrarily without affecting relative motion estimation, whereas the gravity direction and initial velocity must be estimated to ensure accurate inertial propagation.
Static initialization estimates gravity and gyroscope bias from mean IMU measurements and assumes zero velocity.
It therefore requires a stationary interval, outside of which gravity, velocity, and sensor bias are coupled in the integrated measurements.
Beyond static averaging, optimization-based alignment~\cite{wu2011alignment} solves inertial attitude alignment as an eigenvector problem and has been tested under stationary and swaying conditions.
It focuses on initial attitude, rather than jointly estimating an unknown initial velocity during unconstrained motion.
In contrast, \ours{} uses learned motion priors to constrain the gravity direction and initial velocity from IMU measurements alone.

\subsection{Visual- and LiDAR-Inertial Initialization}

Visual-inertial fusion is commonly used for initialization because visual motion adds constraints on the inertial state.
IMU preintegration was first introduced for visual-inertial navigation without known initial conditions~\cite{lupton2012visual}, and closed-form solutions recover velocity and gravity from visual and inertial measurements~\cite{martinelli2014closed}.
VINS-Mono~\cite{qin2018vins} first estimates gyroscope bias and then aligns visual motion with IMU preintegration to recover velocity, gravity, and metric scale.
Inertial-only optimization~\cite{campos2020inertial} uses maximum-a-posteriori estimation to recover scale, gravity direction, velocities, and IMU biases.
It accounts for inertial measurement uncertainty while keeping the visual trajectory fixed.
Despite its name, this method still requires visual poses and is not an IMU-only initializer.
Other methods decouple rotation from translation~\cite{he2023rotation}: they first estimate gyroscope bias from visual--inertial rotational constraints, then solve for initial velocity and gravity without reconstructing 3D points.
Learned priors can also aid this alignment: learned monocular depth provides an additional constraint on visual-inertial initialization~\cite{zhou2022learned}.
MAC-I$^2$~\cite{qiu2026maci2} is the closest method to our covariance-weighted alignment: it uses learned visual and inertial covariance to weight initialization residuals.
These methods all depend on camera observations, which degrade under low light, poor texture, and other adverse conditions~\cite{zhao2024subt}.

LiDAR-estimated motion can also constrain inertial initialization.
LI-Init~\cite{zhu2022robust} aligns LiDAR-estimated motion with IMU measurements to initialize gravity and IMU biases while calibrating the time offset and extrinsic parameters.
It also checks whether the collected motion provides enough excitation.
D-LI-Init~\cite{xu2025dynamic} targets startup during motion.
It iteratively aligns LiDAR--gyroscope odometry with IMU measurements to estimate initial velocity, gravity direction, and biases.
These methods align LiDAR-derived motion constraints with inertial measurements.
\ours{} instead aligns learned body-frame velocities with IMU preintegration and uses learned roll \& pitch as an additional gravity constraint.
It requires neither a camera nor a LiDAR.
The resulting state passes directly to the odometry EKF, which reuses the same Motion Network for velocity updates.

\section{Preliminaries}
\label{sec:preliminary}

\subsection{Notation}

We denote the IMU body frame at time $t_k$ by $\{b_k\}$ and the gravity-aligned world frame, whose heading is arbitrary, by $\{G\}$.
The rotation $\mathbf{R}^{a}_{b}\in SO(3)$ maps vectors from $\{b\}$ to $\{a\}$, and $\mathbf{v}^{a}_{b_k}$ and $\mathbf{p}^{a}_{b_k}$ are the IMU velocity and position at $t_k$ expressed in $\{a\}$; the body-frame velocity is $\mathbf{v}_{b_k}\triangleq\mathbf{v}^{b_k}_{b_k}$.
A hat ($\hat{\cdot}$) marks a network prediction and a bar ($\bar{\cdot}$) a ground-truth value.

\subsection{State Definition}

An EKF estimates the orientation, velocity, position, and IMU biases,
\begin{equation}
\mathbf{X} = \big\{ \mathbf{R}^{G}_{b_k},\; \mathbf{v}^{G}_{b_k},\; \mathbf{p}^{G}_{b_k},\;
\mathbf{b}_a,\; \mathbf{b}_g \big\},
\label{formula:filter_state}
\end{equation}
where $\mathbf{b}_a$ and $\mathbf{b}_g$ are the accelerometer and gyroscope biases.
Before tracking begins, this state must be initialized.
Initial yaw and position are not observable, so initialization estimates
\begin{equation}
\mathcal{X}^{\text{init}} = \big\{ \mathbf{g}^{b_0},\; \mathbf{v}_{b_0},\; \mathbf{b}_g \big\},
\label{formula:init_state}
\end{equation}
where $\mathbf{g}^{b_0}$ is gravity expressed in $\{b_0\}$ and $\mathbf{v}_{b_0}$ is the initial body-frame velocity.
Because the magnitude of gravity is known, only its direction is estimated.
The gyroscope bias $\mathbf{b}_g$ is assumed constant over the initialization window. The accelerometer bias is not estimated and is set to zero because it is coupled with gravity over a short window.

\subsection{IMU Preintegration}

IMU preintegration~\cite{lupton2012visual,forster_imu} summarizes the IMU measurements between $t_i$ and $t_j$ into rotation, velocity, and position increments, denoted by $\Delta\mathbf{R}_{ij}$, $\Delta\mathbf{v}_{ij}$, and $\Delta\mathbf{p}_{ij}$, respectively, expressed in $\{b_i\}$.
Let $\bm{\omega}_s$ and $\mathbf{a}_s$ denote the gyroscope and accelerometer measurements at time $t_s$.
Assuming constant measurements within each sampling interval of duration $\Delta t$ and constant biases over the preintegration interval, the increments are computed as
\begin{equation}
\label{formula:preint_terms}
\begin{aligned}
\Delta\mathbf{R}_{ij} &= \prod\nolimits_{s=i}^{j-1} \Exp\!\big((\bm{\omega}_s-\mathbf{b}_g)\,\Delta t\big), \\
\Delta\mathbf{v}_{ij} &= \sum\nolimits_{s=i}^{j-1} \Delta\mathbf{R}_{is}\,(\mathbf{a}_s-\mathbf{b}_a)\,\Delta t, \\
\Delta\mathbf{p}_{ij} &= \sum\nolimits_{s=i}^{j-1} \Big(\Delta\mathbf{v}_{is}\,\Delta t
   + \tfrac{1}{2}\Delta\mathbf{R}_{is}\,(\mathbf{a}_s-\mathbf{b}_a)\,\Delta t^{2}\Big).
\end{aligned}
\end{equation}
With these increments, the IMU preintegration formulas are
\begin{equation}
\label{formula:imu_integration}
\begin{aligned}
\mathbf{R}^{b_0}_{b_j} &= \mathbf{R}^{b_0}_{b_i}\,\Delta\mathbf{R}_{ij}, \\
\mathbf{v}^{b_0}_{b_j} &= \mathbf{v}^{b_0}_{b_i} + \mathbf{g}^{b_0}\Delta t_{ij}
   + \mathbf{R}^{b_0}_{b_i}\,\Delta\mathbf{v}_{ij}, \\
\mathbf{p}^{b_0}_{b_j} &= \mathbf{p}^{b_0}_{b_i} + \mathbf{v}^{b_0}_{b_i}\Delta t_{ij}
   + \tfrac{1}{2}\mathbf{g}^{b_0}\Delta t_{ij}^{2}
   + \mathbf{R}^{b_0}_{b_i}\,\Delta\mathbf{p}_{ij},
\end{aligned}
\end{equation}
where $\Delta t_{ij}=t_j-t_i$.
In particular, setting $i=0$ and $j=k$ in \eqref{formula:imu_integration} yields $\mathbf{R}^{b_0}_{b_k} = \Delta\mathbf{R}_{0k}$ (hence $\mathbf{R}^{b_k}_{b_0} = \Delta\mathbf{R}_{0k}^{\top}$) and $\mathbf{v}^{b_0}_{b_k} = \mathbf{v}_{b_0} + \mathbf{g}^{b_0}\Delta t_{0k} + \Delta\mathbf{v}_{0k}$.
We denote the covariance of $\Delta\mathbf{v}_{ij}$, propagated from the measurement noise~\cite{forster_imu}, by $\bm{\Sigma}^{\Delta v}_{ij}$.

\section{Methodology}
\label{sec:method}

\begin{figure*}[!t]
\centering
\includegraphics[width=\textwidth]{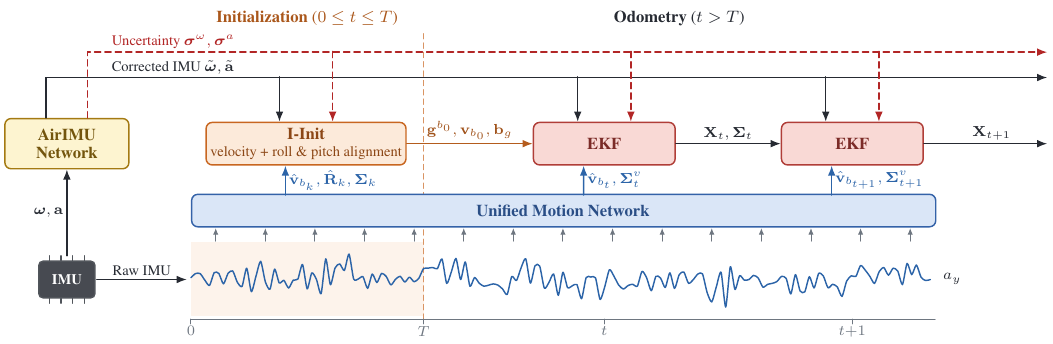}
\caption{\textbf{Overview of \ours{}, unrolled over time.}
AirIMU corrects the raw IMU measurements and predicts their uncertainty for preintegration and EKF propagation.
A unified Motion Network (\cref{fig:motion_net}) processes the raw IMU stream and predicts body-frame velocity, roll \& pitch, and their uncertainties.
During initialization ($0\le t\le T$), \ours{} aligns these predictions with IMU preintegration to estimate $\mathbf{g}^{b_0}$, $\mathbf{v}_{b_0}$, and $\mathbf{b}_g$; afterwards, the EKF fuses velocity predictions from the same network with IMU propagation for odometry.}
\label{fig:system_overview}
\end{figure*}

\ours{} initializes and tracks the state from IMU measurements alone (\cref{fig:system_overview}).
It consists of four parts: an IMU correction model that compensates for systematic sensor errors (\cref{subsec:airimu}), a Motion Network that predicts body-frame velocity and roll \& pitch with their uncertainties (\cref{subsec:transformer}), an initializer that aligns these predictions with IMU preintegration to estimate $\mathcal{X}^{\text{init}}$ (\cref{subsec:init}), and an EKF that fuses the same predictions for odometry (\cref{subsec:closed_loop}).

\subsection{IMU Correction}
\label{subsec:airimu}

Raw IMU measurements contain biases and noise, and integration accumulates their errors over time.
Following AirIMU~\cite{qiu2023airimu}, a learned correction model $c_{\bm{\phi}}$ predicts an additive correction and an uncertainty for each accelerometer and gyroscope measurement,
\begin{equation}
\label{formula:airimu}
\begin{gathered}
\big(\delta\mathbf{a}_s,\, \delta\bm{\omega}_s,\, \bm{\sigma}^{a}_s,\, \bm{\sigma}^{\omega}_s\big) = c_{\bm{\phi}}(\mathbf{a}_s, \bm{\omega}_s), \\
\tilde{\mathbf{a}}_s = \mathbf{a}_s + \delta\mathbf{a}_s,
\qquad
\tilde{\bm{\omega}}_s = \bm{\omega}_s + \delta\bm{\omega}_s.
\end{gathered}
\end{equation}
\ours{} uses the corrected measurements in both initialization and odometry.
During initialization, preintegration \eqref{formula:preint_terms} integrates the corrected measurements $\tilde{\mathbf{a}}_s$ and $\tilde{\bm{\omega}}_s$, and the covariance of the increments is propagated from the predicted uncertainties $\bm{\sigma}^{a}_s$ and $\bm{\sigma}^{\omega}_s$.
During odometry, the EKF propagates the state with the same corrected measurements and uses the predicted uncertainties as process noise.
Because the corrections also compensate for the gyroscope bias, they simplify initialization (\cref{subsec:init}).

\subsection{Motion Network}
\label{subsec:transformer}

\begin{figure}[!t]
\centering
\includegraphics[width=\columnwidth]{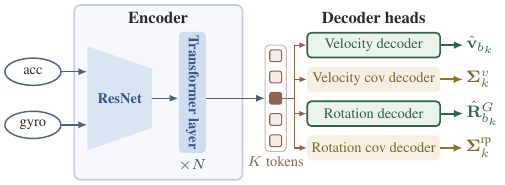}
\caption{\textbf{Unified Motion Network.}
A ResNet embedding and Transformer layers encode raw accelerometer and gyroscope measurements into one token per key-frame.
Four decoder heads map each token~$k$ to the body-frame velocity, the attitude in $\{G\}$, and their covariances.
Only the roll \& pitch of the attitude are used.
The same network serves both initialization and odometry.}
\label{fig:motion_net}
\end{figure}

Body-frame velocity is well suited for initialization: unlike velocity in the world frame, it can be inferred without knowing the global attitude.
AirIO~\cite{qiu2025airio} learns this quantity but also feeds its network an attitude estimate from a separately initialized estimator.
Our Motion Network removes this input and predicts the attitude instead.
Given a window $\mathcal{W}$ of IMU measurements, it makes predictions at $K$ key-frames in the window,
\begin{equation}
\label{formula:motion_net}
\big(\hat{\mathbf{v}}_{b_k},\; \bm{\Sigma}^{v}_k,\; \hat{\mathbf{R}}^{G}_{b_k},\; \bm{\Sigma}^{\text{rp}}_k\big)_{k=1}^{K}
= f_{\bm{\theta}}(\mathcal{W}),
\end{equation}
where $\hat{\mathbf{v}}_{b_k}$ is the body-frame velocity with diagonal covariance $\bm{\Sigma}^{v}_k$, and $\hat{\mathbf{R}}^{G}_{b_k}$ is the attitude with roll \& pitch covariance $\bm{\Sigma}^{\text{rp}}_k\in\mathbb{R}^{2\times 2}$.
Because heading cannot be inferred from IMU measurements, only roll \& pitch are supervised and used.
Notice that the network relies solely on IMU measurements, so its predictions are available from the first window onward.

The Motion Network $f_{\bm{\theta}}$ is a Transformer encoder~\cite{vaswani2017attention} (\cref{fig:motion_net}).
A convolutional ResNet embedding converts the IMU window into one token per key-frame, and self-attention layers aggregate motion context across the window.
Four decoder heads map each token to velocity, attitude, and their covariances; the attitude head is a continuous rotation representation~\cite{zhou2019continuity}.
Because the embedding and the positional encoding accept any window length, the same network can thus process the short windows of initialization and the long windows of odometry.

\textbf{Training.}
We supervise the velocity and roll \& pitch predictions at each key-frame using ground-truth measurements. The velocity residual is defined as $\mathbf{e}^{v}_k = \hat{\mathbf{v}}_{b_k}-\bar{\mathbf{v}}_{b_k}$.
Since global yaw is unobservable from IMU measurements alone, we align the ground-truth attitude with the predicted yaw and define the roll \& pitch residual as
\begin{equation}
\label{formula:tilt_residual}
\mathbf{e}^{\text{rp}}_k =
\Big[\Log\Big(
\bar{\mathbf{R}}^{\text{align}}_{b_k}
\big(\hat{\mathbf{R}}^{G}_{b_k}\big)^{\!\top}
\Big)\Big]_{xy},
\end{equation}
where $\bar{\mathbf{R}}^{\text{align}}_{b_k}$ denotes the yaw-aligned ground-truth attitude and $[\cdot]_{xy}$ selects the roll \& pitch components of the rotation vector.
To account for motion-dependent prediction uncertainty, we jointly learn the motion predictions and their covariances using the Gaussian negative log-likelihood, following TLIO~\cite{tlio} and AirIO~\cite{qiu2025airio}.
The learned covariances enable uncertainty-aware weighting of the motion constraints in both initialization and odometry.
\begin{equation}
\label{formula:cov_loss}
\begin{aligned}
\mathcal{L}_{\Sigma} = \frac{1}{K}\sum_{k=1}^{K}\Big(
&\big\|\mathbf{e}^{v}_k\big\|^2_{\bm{\Sigma}^{v}_k} + \ln\det\bm{\Sigma}^{v}_k \\
+\; &\big\|\mathbf{e}^{\text{rp}}_k\big\|^2_{\bm{\Sigma}^{\text{rp}}_k} + \ln\det\bm{\Sigma}^{\text{rp}}_k \Big).
\end{aligned}
\end{equation}

\subsection{IMU-Only Initialization}
\label{subsec:init}

We estimate
$\mathcal{X}^{\text{init}}
=\{\mathbf{g}^{b_0},\mathbf{v}_{b_0},\mathbf{b}_g\}$
by aligning the prediction from the motion network  with IMU preintegration
over an initialization window.
Preintegration relates the initial state to subsequent motion
through inertial dynamics, while the network provides learned
velocity and roll \& pitch constraints without requiring an initial
state estimate.
These predictions can therefore constrain the unknown initial
state by enforcing consistency with the preintegrated motion.
Specifically, the velocity residual jointly constrains the initial velocity and gravity direction, while the roll \& pitch residual further constrains the gravity direction and gyroscope bias.

\textbf{Velocity residual.}
Given a candidate initial state, setting $i=0$ and $j=k$ in \eqref{formula:imu_integration} yields the velocity at key-frame $k$ in $\{b_0\}$.
Rotating this velocity into $\{b_k\}$ via $\Delta\mathbf{R}_{0k}^{\top}$ permits direct comparison with the network prediction:
\begin{equation}
\label{formula:init_res}
\begin{aligned}
\mathbf{v}_{b_k}
&= \Delta\mathbf{R}_{0k}^{\top}
\big(
\mathbf{v}_{b_0}
+ \mathbf{g}^{b_0}\Delta t_{0k}
+ \Delta\mathbf{v}_{0k}
\big), \\
\mathbf{r}^{v}_k
&= \hat{\mathbf{v}}_{b_k}
- \mathbf{v}_{b_k}.
\end{aligned}
\end{equation}
Both terms represent the same body-frame velocity, but the
preintegrated velocity depends explicitly on the unknown
initial state, whereas the network prediction does not.
For fixed preintegrated increments, initial velocity contributes
a constant offset in $\{b_0\}$, while the gravity contribution
scales with $\Delta t_{0k}$.
Residuals across multiple key-frames distinguish these effects
and jointly constrain initial velocity and gravity.

We approximate the residual covariance by combining the
predicted velocity covariance with the propagated covariance
of the preintegrated velocity increment:
\begin{equation}
\label{formula:init_cov}
\tilde{\bm{\Sigma}}^{v}_k
=
\bm{\Sigma}^{v}_k
+
\Delta\mathbf{R}_{0k}^{\top}
\bm{\Sigma}^{\Delta v}_{0k}
\Delta\mathbf{R}_{0k}.
\end{equation}
This approximation treats $\Delta\mathbf{R}_{0k}$ as fixed
and neglects correlations between the network and
preintegration errors.

\textbf{Roll \& pitch residual.}
The predicted roll \& pitch additionally constrain gravity
direction without coupling it to initial velocity.
Let $\mathbf{u}=\mathbf{g}^{b_0}/\|\mathbf{g}^{b_0}\|$ denote
the initial gravity direction.
Its direction at key-frame $k$ is
$\Delta\mathbf{R}_{0k}^{\top}\mathbf{u}$ in $\{b_k\}$.
Consistency with the predicted attitude requires this vector
to be vertical when mapped into the gravity-aligned frame
$\{G\}$.
We therefore define
\begin{equation}
\label{formula:init_rp}
\mathbf{r}^{\text{rp}}_k
=
\mathbf{S}\hat{\mathbf{R}}^{G}_{b_k}
\Delta\mathbf{R}_{0k}^{\top}\mathbf{u},
\qquad
\mathbf{S}
=
\begin{bmatrix}
0 & 1 & 0 \\
-1 & 0 & 0
\end{bmatrix}.
\end{equation}
The matrix $\mathbf{S}$ extracts the horizontal components.
The vertical-alignment condition is unaffected by the
arbitrary heading of $\{G\}$ and therefore requires
no heading reference.
We weight this residual with the predicted roll \& pitch
covariance $\bm{\Sigma}^{\text{rp}}_k$.

Through the dependence of $\Delta\mathbf{R}_{0k}$ on
$\mathbf{b}_g$, this residual also constrains gyroscope bias:
bias-induced errors in the integrated rotations produce
disagreement between the propagated gravity directions
and the predicted roll \& pitch across the window.

\textbf{Joint optimization.}
We combine the two residuals in a weighted least-squares
objective:
\begin{equation}
\label{formula:init_opt_rp}
\mathcal{L}\big(\mathcal{X}^{\text{init}}\big)
=
\underbrace{
\sum_{k=1}^{K}
\big\|\mathbf{r}^{v}_k\big\|^2_
{\tilde{\bm{\Sigma}}^{v}_k}
}_{\mathcal{L}_{v}}
+
\underbrace{
\sum_{k=1}^{K}
\big\|\mathbf{r}^{\text{rp}}_k\big\|^2_
{\bm{\Sigma}^{\text{rp}}_k}
}_{\mathcal{L}_{\text{rp}}}.
\end{equation}
Together, the velocity and roll \& pitch constraints enforce
consistency between learned motion priors and inertial
dynamics across the initialization window.
Both residuals depend on gyroscope bias through the
preintegrated increments.

We minimize \eqref{formula:init_opt_rp} using Gauss--Newton,
optimizing gravity direction while keeping its magnitude fixed.
The initial gravity direction and velocity are obtained
from the network predictions, and gyroscope bias is
initialized to zero.
Since the IMU correction model compensates for systematic sensor errors, we fix $\mathbf{b}_g=\mathbf{0}$ during initialization when using the corrected measurements.

\subsection{Extended Kalman Filter}
\label{subsec:closed_loop}

After initialization, an EKF estimates the full state $\mathbf{X}$, following AirIO~\cite{qiu2025airio}.

\textbf{Filter initialization.}
The filter starts from $\mathcal{X}^{\text{init}}$.
The estimated gravity direction sets the initial roll \& pitch, which rotate the initial velocity into $\{G\}$.
Yaw and position only fix the reference frame and start at zero, and the gyroscope bias starts at its estimate.

\textbf{IMU propagation.}
The filter integrates the AirIMU-corrected measurements in $\{G\}$ and uses their predicted uncertainties as process noise.

\textbf{Velocity update.}
Each velocity prediction of the Motion Network serves as an observation of the body-frame velocity,
\begin{equation}
\label{formula:ekf_update}
\mathbf{h}(\mathbf{X}_k) =
\big(\mathbf{R}^{G}_{b_k}\big)^{\!\top}
\mathbf{v}^{G}_{b_k},
\quad
\mathbf{z}_k = \hat{\mathbf{v}}_{b_k},
\quad
\operatorname{Cov}(\mathbf{z}_k) = \bm{\Sigma}^{v}_k.
\end{equation}
Because this observation is expressed in the body frame, the update corrects both velocity and orientation.
The predicted velocity covariance $\bm{\Sigma}^{v}_k$ serves as the measurement noise covariance in the EKF update, allowing the Kalman gain to adapt to the prediction uncertainty.

\section{Experiments}
\label{sec:experiments}
\begin{table*}[!t]
    \centering
    \captionsetup{font=small}
    \caption{\textbf{Initialization on EuRoC.}
    Velocity RMSE, gravity-direction error, relative gyroscope bias-magnitude error, and success rate (SR) at a nominal
    initialization duration of 2.5~s.
    Visual-inertial methods use a camera + IMU; the IMU-only methods do not.
    Bold values indicate the best result in each column across all methods
    (lowest error).}

    \small
    \setlength{\tabcolsep}{3pt}
    \renewcommand{\arraystretch}{1}

    \resizebox{\textwidth}{!}{
        \begin{tabular}{l *{12}{c} c c}
            \toprule

            \multirow{2}{*}{Method}
            & \multicolumn{2}{c}{MH02}
            & \multicolumn{2}{c}{MH04}
            & \multicolumn{2}{c}{V101}
            & \multicolumn{2}{c}{V103}
            & \multicolumn{2}{c}{V202}
            & \multicolumn{2}{c}{Avg.}
            & \multirow{2}{*}{$e_b$ (\%) $\downarrow$} & \multirow{2}{*}{\textbf{SR $\uparrow$}}
            \\

            \cmidrule(lr){2-3}
            \cmidrule(lr){4-5}
            \cmidrule(lr){6-7}
            \cmidrule(lr){8-9}
            \cmidrule(lr){10-11}
            \cmidrule(lr){12-13}

            & Vel(m/s)
            & G.Dir($\degree$)
            & Vel(m/s)
            & G.Dir($\degree$)
            & Vel(m/s)
            & G.Dir($\degree$)
            & Vel(m/s)
            & G.Dir($\degree$)
            & Vel(m/s)
            & G.Dir($\degree$)
            & Vel(m/s)
            & G.Dir($\degree$)
            & &
            \\

            \midrule

            \multicolumn{15}{l}{
                \textit{Visual-inertial initialization}
            }
            \\

            VINS-Mono
            & \textbf{0.085} & 1.093
            & 0.367 & 1.447
            & \textbf{0.107} & 1.582
            & \textbf{0.187} & 2.748
            & \textbf{0.100} & \textbf{1.182}
            & \textbf{0.169} & 1.611
            & 7.180 & \textcolor{c4}{\textbf{0.51}}
            \\

            \midrule

            \multicolumn{15}{l}{
                \textit{IMU-only initialization}
            }
            \\

            Network Init
            & 0.212 & 5.497
            & 0.259 & 5.775
            & 0.218 & 5.537
            & 0.372 & 6.397
            & 0.365 & 5.576
            & 0.285 & 5.757
            & -- & \textcolor{c2}{\textbf{0.25}}
            \\

            \ours{} w/o AirIMU w/o \rpaiding{}
            & 0.221 & 5.930
            & 0.275 & 6.062
            & 0.230 & 6.140
            & 0.334 & 6.430
            & 0.335 & 5.677
            & 0.279 & 6.048
            & -- & \textcolor{c1}{\textbf{0.13}}
            \\

            \ours{} w/o AirIMU
            & 0.211 & 2.170
            & 0.255 & 2.259
            & 0.217 & 2.109
            & 0.342 & 4.922
            & 0.347 & 3.751
            & 0.274 & 3.042
            & 4.630 & \textcolor{c5}{\textbf{0.86}}
            \\

            \ours{} w/o \rpaiding{}
            & 0.207 & 0.883
            & 0.254 & 1.137
            & 0.213 & 1.339
            & 0.330 & 1.816
            & 0.335 & 2.097
            & 0.268 & 1.454
            & \textbf{0.017} & \textcolor{c6}{\textbf{0.95}}
            \\

            \rowcolor{ourrow}
            \textbf{\ours{}}
            & 0.207 & \textbf{0.879}
            & \textbf{0.253} & \textbf{1.131}
            & 0.213 & \textbf{1.329}
            & 0.330 & \textbf{1.803}
            & 0.335 & 2.084
            & 0.267 & \textbf{1.445}
            & \textbf{0.017} & \textcolor{c6}{\textbf{0.95}}
            \\

            \bottomrule
        \end{tabular}
    }

    \parbox{\textwidth}{
        \footnotesize
        \textit{Vel} is the body-frame velocity RMSE over the segment's key-frames.
        For \ours{} w/o \rpaiding{} and \ours{}, $e_b$ measures the AirIMU's bias compensation. A dash indicates no bias estimate.
        SR requires gravity-direction error $<5\degree$ \emph{and} velocity RMSE below
        $0.5$~m/s.
    }

    \vspace{-5pt}
    \label{tab:init_euroc}
\end{table*}

\begin{table}[!t]
\centering
\captionsetup{font=small}
\caption{\textbf{Inertial odometry accuracy: ATE and AVE.}
\textbf{Init}: the initial state is supplied by ground truth (Oracle) or estimated by IMU-only initialization (\cref{subsec:init}).
IMU-only runs are aligned only in initial heading and position, and both protocols use the same scoring intervals (\cref{subsubsec:protocol}).
Bold values indicate the lowest error in each column across all methods, including ties.}
\small
\setlength{\tabcolsep}{4pt}
\renewcommand{\arraystretch}{1}
\resizebox{\columnwidth}{!}{
\begin{tabular}{l c cc cc cc}
\toprule
\multirow{2}{*}{Method} & \multirow{2}{*}{Init}
& \multicolumn{2}{c}{EuRoC} & \multicolumn{2}{c}{Blackbird}
& \multicolumn{2}{c}{TLIO} \\
\cmidrule(lr){3-4}\cmidrule(lr){5-6}\cmidrule(lr){7-8}
& & ATE & AVE & ATE & AVE & ATE & AVE \\
\midrule
\multicolumn{8}{l}{\textit{Oracle-initialized EKF}} \\
TLIO EKF~\cite{tlio}            & Oracle & 4.279 & 0.838 & 8.294 & 2.146 & 1.702 & 0.092 \\
AirIO EKF~\cite{qiu2025airio}  & Oracle & 3.245 & \textbf{0.264} & \textbf{2.331} & 0.219 & 1.834 & 0.089 \\
\rowcolor{ourrow} \textbf{Ours EKF}  & Oracle & 2.970 & 0.340 & 2.759 & 0.204 & 1.353 & \textbf{0.067} \\
\midrule

\multicolumn{8}{l}{\textit{EKF with IMU-only initialization}} \\
Network Init         & IMU-only & 3.064 & 0.342 & 2.902 & \textbf{0.200} & 1.359 & 0.068 \\
\ours{} w/o \rpaiding{} & IMU-only & 3.002 & 0.348 & 2.777 & 0.204 & \textbf{1.348} & \textbf{0.067} \\
\rowcolor{ourrow}
\textbf{\ours{}}                 & IMU-only & \textbf{2.907} & 0.343 & 2.791 & 0.202 & 1.349 & 0.068 \\
\bottomrule
\end{tabular}
}
\parbox{\linewidth}{\footnotesize
All our EKF runs use AirIMU-corrected propagation, and \ours{} and \ours{} w/o \rpaiding{}
use AirIMU-corrected preintegration.}
\label{tab:io_main}
\end{table}

\subsection{Experimental Setup}
\label{subsubsec:protocol}

\textbf{Datasets.}
We evaluate on three datasets that span aerial and pedestrian motion: EuRoC~\cite{burri2016euroc}, recorded on a micro aerial vehicle; Blackbird~\cite{blackbird}, which contains aggressive quadrotor flights; and the TLIO dataset~\cite{tlio}, recorded with a head-mounted device.
A Motion Network and an AirIMU model are trained for each dataset.

\textbf{Baselines.}
For initialization, we compare with the visual-inertial initializer, VINS-Mono~\cite{qin2018vins}.
For odometry, we compare with the EKF variants of TLIO~\cite{tlio}, which fuses learned displacement with integration, and AirIO~\cite{qiu2025airio}, which fuses body-frame velocity with integration like ours but feeds an attitude estimate to its network.

\textbf{Variants.}
\ours{} aligns predicted velocities with AirIMU-corrected preintegration and uses predicted roll and pitch to constrain gravity (\rpaiding{}).
In our experiments, we remove AirIMU (use raw IMU measurements), \rpaiding{} (use only the velocity residual), or both.
Network Init returns the network's initial guess without optimization.

\textbf{Protocols.}
We run the same EKF under oracle initialization, which supplies the ground-truth initial state, and under IMU-only initialization.
Oracle-initialized trajectories are scored without alignment.
With IMU-only initialization, the initial heading and position are unobservable, so we remove only these offsets at the first frame; initial roll \& pitch errors and the drift they cause remain in the scores.
Both protocols are scored over the same interval: the IMU-only run initializes from the first window and replays the buffered IMU measurements from its first key-frame.

\textbf{Metrics.}
\label{subsubsec:metrics}
Initialization is evaluated on $2.5$~s segments of the EuRoC evaluation sequences; a hat denotes an estimate and a bar its ground-truth reference.
We report the gravity-direction error $e_g$, the angle between the estimated and ground-truth gravity in degrees, and the velocity RMSE $e_v$ over the $N$ key-frames of a segment, computed in each key-frame's body frame~\cite{qiu2026maci2}:
\begin{equation}
\label{formula:metric_init}
\begin{aligned}
e_g &= \arccos\!\left(\frac{\hat{\mathbf{g}}^{\top}\bar{\mathbf{g}}}{\|\hat{\mathbf{g}}\|_2\|\bar{\mathbf{g}}\|_2}\right), \\
e_v &= \sqrt{\frac{1}{N}\sum_{k=1}^{N}\|\hat{\mathbf{v}}_{b_k}-\bar{\mathbf{v}}_{b_k}\|_2^2}.
\end{aligned}
\end{equation}
An initialization succeeds if $e_g<5\degree$ and $e_v<0.5$~m/s, and the success rate (SR) is the fraction of successful segments.
The relative bias-magnitude error $e_b = \big|\|\hat{\mathbf{b}}_g\|_2-\|\bar{\mathbf{b}}_g\|_2\big|/\|\bar{\mathbf{b}}_g\|_2$ compares the estimated gyroscope bias with the mean ground-truth bias $\bar{\mathbf{b}}_g$ over the segment.
For odometry, we report the absolute translation error (ATE, m) and absolute velocity error (AVE, m/s), the mean norms of the position and velocity errors over $N$ evaluated timestamps:
\begin{equation}
\label{formula:metric_odometry}
\begin{aligned}
\mathrm{ATE} &= \frac{1}{N}\sum\nolimits_{k=1}^{N}\|\hat{\mathbf{p}}^{G}_{b_k}-\bar{\mathbf{p}}^{G}_{b_k}\|_2, \\
\mathrm{AVE} &= \frac{1}{N}\sum\nolimits_{k=1}^{N}\|\hat{\mathbf{v}}^{G}_{b_k}-\bar{\mathbf{v}}^{G}_{b_k}\|_2.
\end{aligned}
\end{equation}

\subsection{Initialization Accuracy}
\label{subsec:res_init}

Using only IMU, \ours{} succeeds on 95\% of EuRoC segments, compared with 51\% for VINS-Mono (\cref{tab:init_euroc}).
\ours{} estimates the gravity direction more accurately on four of the five sequences, with a mean error of $1.445\degree$ versus $1.611\degree$ for VINS-Mono.
The relative error in gyroscope bias magnitude is also lower (0.017\% versus 7.18\%).
\ours{}'s velocity RMSE is comparable to VINS-Mono's (0.169~m/s versus 0.267~m/s for \ours{})

Roll and pitch aiding has the greatest impact when \ours{} uses raw IMU measurements.
The additional constraints on gravity largely improves the gravity-direction error, from $6.048\degree$ to $3.042\degree$, and raise the success rate from 13\% to 86\%.
Once AirIMU compensates for gyroscope bias, velocity constraints alone suffice to reach 95\% success.
Adding \rpaiding{} then reduces the gravity-direction error by just $0.009\degree$ and leaves the success rate unchanged.

\subsection{Odometry Accuracy}
\label{subsec:res_io}

IMU-only initialization preserves odometry accuracy.
As shown in \cref{tab:io_main}, odometry initialized by \ours{} reaches an ATE of 2.91, 2.79, and 1.35~m on EuRoC, Blackbird, and TLIO, respectively, within 0.07~m of oracle initialization on every dataset, and alignment reduces the ATE relative to Network Init on all three.
Among the oracle-initialized EKF variants, our Motion Network attains the lowest ATE on EuRoC (2.97~m) and TLIO (1.35~m) without attitude input, whereas AirIO EKF is more accurate on Blackbird (2.33 versus 2.76~m).

\subsection{Network-Only Odometry}
\label{subsec:res_network_only}
\begin{table}[!t]
\centering
\captionsetup{font=small}
\caption{\textbf{Network-only inertial odometry accuracy: ATE and AVE.}
All methods use oracle initialization and integrate their network predictions without an EKF.
Bold values indicate the lowest error in each column, including ties.}
\small
\setlength{\tabcolsep}{4pt}
\renewcommand{\arraystretch}{1}
\resizebox{\columnwidth}{!}{
\begin{tabular}{l c cc cc cc}
\toprule
\multirow{2}{*}{Method} & \multirow{2}{*}{Init}
& \multicolumn{2}{c}{EuRoC} & \multicolumn{2}{c}{Blackbird}
& \multicolumn{2}{c}{TLIO} \\
\cmidrule(lr){3-4}\cmidrule(lr){5-6}\cmidrule(lr){7-8}
& & ATE & AVE & ATE & AVE & ATE & AVE \\
\midrule
RoNIN~\cite{ronin}          & Oracle & 7.604 & 0.625 & 8.830 & 0.520 & 2.193 & 0.092 \\
TLIO~\cite{tlio}            & Oracle & 4.377 & 0.560 & 9.123 & 0.618 & 2.718 & 0.119 \\
AirIO~\cite{qiu2025airio}  & Oracle & 3.831 & \textbf{0.286} & 3.046 & 0.185 & 2.191 & 0.102 \\
\rowcolor{ourrow} \textbf{Ours}  & Oracle & \textbf{3.255} & 0.360 & \textbf{2.823} & \textbf{0.133} & \textbf{1.380} & \textbf{0.069} \\
\bottomrule
\end{tabular}
}
\label{tab:io_network_only}
\end{table}

Our unified Motion Network is accurate even without an EKF.
\Cref{tab:io_network_only} compares it with prior learning-based IO when the network predictions are integrated directly, with all methods under oracle initialization.
Our Motion Network attains the lowest ATE on all three datasets and reduces the ATE of AirIO, whose network additionally receives an attitude estimate, by 15\%, 7\%, and 37\% on EuRoC, Blackbird, and TLIO, respectively.
AirIO attains a lower AVE only on EuRoC (0.286 versus 0.360~m/s).

\section{Ablation Study and Analysis}
\label{sec:ablation}

\begin{figure*}[!t]
\centering
\includegraphics[width=0.95\textwidth]{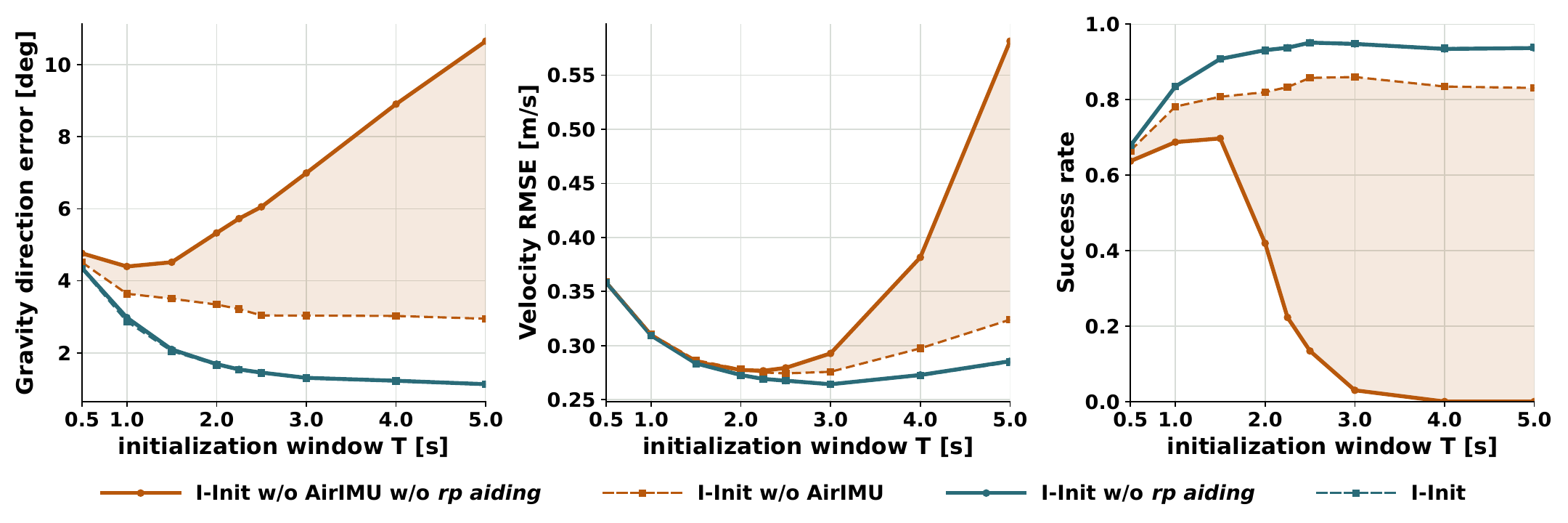}
\caption{\textbf{Roll \& pitch aiding and initialization window length on EuRoC.}
Gravity-direction error (left), velocity error (middle), and success rate (right) for windows of $0.5$--$5.0$~s.
Shading shows the improvement from \rpaiding{} on raw IMU data.}
\label{fig:window_length_sweep}
\end{figure*}

\begin{table}[!t]
\begingroup
\centering
\captionsetup{font=small}
\caption{\textbf{Learned covariances in the EKF.}
The Motion Network's measurement covariance $R$ and AirIMU's propagation covariance $Q$ are either learned (\cmark) or replaced by identity (\xmark).
All variants use oracle initialization and AirIMU-corrected IMU measurements. Bold: lowest error per column.}
\small
\setlength{\tabcolsep}{4pt}
\renewcommand{\arraystretch}{1.1}
\resizebox{\columnwidth}{!}{
\begin{tabular}{cc cc cc cc}
\toprule
\multicolumn{2}{c}{Learned covariance} & \multicolumn{2}{c}{EuRoC} & \multicolumn{2}{c}{Blackbird} & \multicolumn{2}{c}{TLIO} \\
\cmidrule(lr){1-2}\cmidrule(lr){3-4}\cmidrule(lr){5-6}\cmidrule(lr){7-8}
Network $R$ & AirIMU $Q$ & ATE & AVE & ATE & AVE & ATE & AVE \\
\midrule
\xmark & \xmark & 3.236 & 0.374 & 3.460 & 0.309 & 2.341 & 0.104 \\
\xmark & \cmark & 16.768 & 1.189 & 59.640 & 1.901 & 3.518 & 0.150 \\
\cmark & \xmark & 3.083 & 0.439 & 3.540 & 1.184 & 3.081 & 0.142 \\
\rowcolor{ourrow}
\cmark & \cmark & \textbf{2.970} & \textbf{0.340} & \textbf{2.759} & \textbf{0.204} & \textbf{1.353} & \textbf{0.067} \\
\bottomrule
\end{tabular}
}
\label{tab:ablation_ekf_cov}
\par
\endgroup

\end{table}

\subsection{Gravity Constraints Improve Initialization}
\label{subsec:ablation_rp}
\label{subsec:ablation_window}

The curves for \ours{} and \ours{} w/o \rpaiding{} nearly overlap in all three panels of \cref{fig:window_length_sweep}.
As the window length increases from 1 to 5~s, gravity-direction error decreases in three of the four variants.
The only exception is velocity-only alignment on raw IMU data, for which the error rises from $4.4\degree$ to $10.7\degree$.
Velocity RMSE is lowest at 2--3~s for all four variants.
The two variants with AirIMU have the highest success rates at every window length tested.
We use 2.5~s, the shortest window at which both AirIMU variants reach 95\% success.

By correcting gyroscope bias before preintegration, AirIMU limits the drift that accumulates overtime.
This improves gravity and velocity estimates over longer windows, leaving little room for further gains from \rpaiding{}.
Without AirIMU, predicted roll and pitch constrain the initial gravity direction estimate.
On raw IMU data, these constraints reduce gravity-direction error by 72\% and raise the success rate from zero to about 83\% at 5~s.

\begin{figure}[!t]
\centering
\includegraphics[width=\columnwidth]{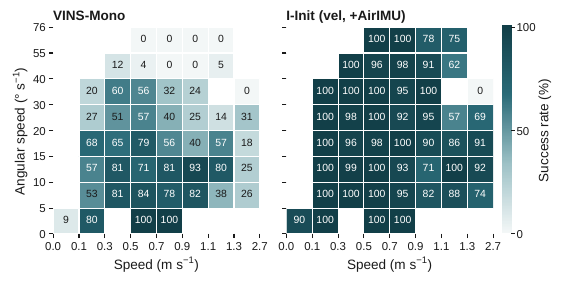}
\caption{\textbf{Initialization success across motion regimes on EuRoC.}
Matched 2.5~s segments are binned by speed and angular speed; each cell reports the success rate of VINS-Mono~\cite{qin2018vins} (left) and \ours{} w/o \rpaiding{} (right). Blank cells contain no segments.}

\label{fig:ablation_vins_robustness}
\end{figure}

\subsection{Both Covariances Should Be Learned}
\label{subsec:ablation_cov}

\Cref{tab:ablation_ekf_cov} replaces the Motion Network's measurement covariance $R$ and AirIMU's propagation covariance $Q$ with identity matrices.
Learning both yields the lowest ATE and AVE on all three datasets, whereas learning only one can be worse than learning neither: learned $Q$ with identity $R$ reaches an ATE of 59.6~m on Blackbird.
An identity $R$, i.e., a velocity standard deviation of 1~m/s, far exceeds the network's actual error, so the filter discounts the velocity updates and drifts; an identity $Q$ overstates the IMU noise and discards the short-term accuracy of propagation.
Because the filter weighs updates against propagation by the relative scale of $R$ and $Q$, the two are effective only when both are learned.

\subsection{Robust Where Exteroceptive Initialization Fails}
\label{subsec:ablation_robustness}

Initialization from exteroceptive sensors requires them to observe informative motion: visual initialization needs trackable features and sufficient parallax, and LiDAR-inertial initialization checks for sufficient motion excitation~\cite{zhu2022robust}.
\ours{} has no such dependence on scene appearance or geometry.
\Cref{fig:ablation_vins_robustness} tests where this matters, using VINS-Mono as a representative visual-inertial initializer and binning the matched EuRoC segments by speed and angular speed.
Under fast rotation (above $40\degree$/s), VINS-Mono succeeds on at most 12\% of the segments in any cell, whereas \ours{} succeeds on 62--100\%.
Near standstill (below 0.1~m/s), where the camera observes little parallax, VINS-Mono succeeds on 9\% of the segments and \ours{} on 90\%.
\ours{} thus complements exteroceptive initialization in exactly the regimes where exteroceptive sensors fall short.

\section{Conclusion}
\label{sec:conclusion}

We have presented \ours{}, an IMU-only method that initializes the gravity direction, initial velocity, and gyroscope bias of learning-based inertial odometry by aligning learned body-frame velocity and roll \& pitch with IMU preintegration.
Our results show that an IMU alone can initialize state estimation during motion: on EuRoC, \ours{} initializes successfully on 95\% of segments, compared with 51\% for visual-inertial VINS-Mono, and on all three datasets, odometry initialized by \ours{} stays within 0.07~m ATE of oracle initialization.

For the SLAM community, this offers a simple and robust way to initialize.
\ours{} requires no camera or LiDAR, no extrinsic calibration, and it remains reliable under fast rotation and near standstill, where visual initialization collapses.
It can therefore start a SLAM system, or re-initialize it after tracking loss, precisely when exteroceptive sensing is unreliable.

Despite its robustness under aggressive motion and high success rate, \ours{} still has some limitations.
The Motion Network and AirIMU are trained for each platform with ground-truth motion and do not generalize across platforms, so a new platform requires its own training data.
Its gyroscope-bias estimate is coarse and serves as an initial value for the filter to refine, not as a calibration.
In addition, yaw and position remain unobservable, and the accelerometer bias is not estimated.
Future work will pursue platform-agnostic motion learning and integrate \ours{} as an initialization and recovery module in multi-sensor SLAM.


\bibliographystyle{bibliography/IEEEtran}
\bibliography{bibliography/papers, bibliography/yuheng}
\clearpage 
\appendices

\section{Motion Network Details}
\label{sec:appendix}

\textbf{Architecture.}
A residual one-dimensional convolution with kernel size $16$ and stride $8$ embeds $1024$ six-channel IMU samples into $127$ tokens, one per key-frame.
The key-frames are therefore spaced uniformly by the stride; unlike keyframes in visual SLAM, they are not selected.
Sinusoidal positional encodings are added to the tokens, which then pass through $6$ pre-norm attention blocks with $6$ heads each.
Attention is unmasked, so the predictions for a window become available once the entire window has arrived.
Four two-layer multilayer perceptron (MLP) heads of width $128$ produce the outputs in \eqref{formula:motion_net}.
The velocity-uncertainty head predicts the per-axis standard deviation $\bm{\sigma}^{v}_k$, so that $\bm{\Sigma}^{v}_k=\operatorname{diag}(\bm{\sigma}^{v}_k)^2$.
The attitude head regresses a six-dimensional vector $[\mathbf{c}_1^{\top},\mathbf{c}_2^{\top}]^{\top}$~\cite{zhou2019continuity}; Gram--Schmidt orthonormalization of $\mathbf{c}_1$ and $\mathbf{c}_2$, completed by their cross product, gives $\hat{\mathbf{R}}^{G}_{b_k}$.
The roll \& pitch uncertainty head predicts a lower-triangular Cholesky factor of $\bm{\Sigma}^{\text{rp}}_k$ with log-scale diagonal entries, which guarantees a positive-definite covariance.

\textbf{Loss.}
Changing the predicted heading rotates $\mathbf{e}^{\text{rp}}_k$ in \eqref{formula:tilt_residual} within the horizontal plane without changing its norm, so the error is invariant to heading.

\textbf{Training.}
Each dataset's Motion Network is trained on random 1024-sample IMU windows with AdamW for 400 epochs, with batch size 64, weight decay $10^{-3}$, and cosine learning-rate decay from $10^{-3}$ to $10^{-6}$; checkpoints are selected by validation performance.
The AirIMU correction is trained separately for each dataset~\cite{qiu2023airimu}.

\section{Initialization and Filter Details}

\textbf{Initialization window.}
Initialization uses an IMU window of nominal duration $T$, shorter than the $1024$-sample training window, and only the network predictions at its key-frames.

\textbf{Solver.}
The initial guess sets the gravity direction from the predicted roll \& pitch, scaled to the known gravity magnitude, and the initial velocity from the first velocity prediction; Network Init returns this guess without refinement.
Each Gauss--Newton iteration updates the gravity direction through a two-parameter retraction on the tangent space of $S^2$ and the velocity in $\mathbb{R}^3$.
When the gyroscope bias is estimated, it starts from $\mathbf{b}_g=\mathbf{0}$, and each step updates the gravity direction, initial velocity, and bias jointly.
Because the bias may move far from zero, where the first-order bias correction of standard preintegration~\cite{forster_imu} becomes inaccurate, we recompute the preintegrated increments and their covariance after each step.
With AirIMU correction, the bias is fixed and the increments are preintegrated once.

\textbf{Accelerometer bias.}
Over a short window, the accelerometer bias is strongly coupled with gravity, so it is not estimated during initialization; when enabled, AirIMU correction compensates systematic sensor errors before preintegration.

\textbf{Filter initialization.}
Yaw, position, and accelerometer bias are set to zero.
The gyroscope bias is set to the estimate of roll \& pitch-aided alignment when available and to zero otherwise.
The filter corrects the state and covariance with the innovation $\mathbf{z}_k-\mathbf{h}(\mathbf{X}_k)$, evaluated at the propagated state, and cross-correlations in the state covariance carry each correction to orientation, position, and biases.

\section{Dataset Details}

On EuRoC, we train on \texttt{MH01}, \texttt{MH03}, \texttt{MH05}, \texttt{V102}, \texttt{V201}, and \texttt{V203}, and evaluate on \texttt{MH02}, \texttt{MH04}, \texttt{V101}, \texttt{V103}, and \texttt{V202}.
For Blackbird, we use 75 training, 9 test, and 10 evaluation flights; for TLIO, we follow the published split and protocol.

\end{document}